\documentclass[10pt,twocolumn,letterpaper]{article}
\usepackage[OT1]{fontenc}

\usepackage[pagenumbers]{cvpr} 

\newcommand{\TODO}[1]{\textbf{\color{red}[TODO: #1]}}
\renewcommand{\TODO}[1]{}

\usepackage{microtype}

\renewcommand{\paragraph}[1]{\vspace{.35em}\noindent\textbf{#1.}}

\definecolor{cvprblue}{rgb}{0.21,0.49,0.74}
\usepackage[breaklinks,colorlinks,allcolors=cvprblue]{hyperref}

\def\confName{CVPR}
\def\confYear{2027}

\title{WorldBind: Surfel-Anchored Memory for Persistent World Generation}

\author{
Zijie Wu$^{1,2}$\hspace{0.8em}%
Wenbo Hu$^{2\dagger}$\hspace{0.8em}%
Wangbo Yu$^{2}$\hspace{0.8em}%
Kunhao Liu$^{2}$\hspace{0.8em}%
Menghan Xia$^{1}$\hspace{0.8em}%
Ying Shan$^{2}$\hspace{0.8em}%
Xiang Bai$^{1*}$ \\[4pt]
{\normalsize $^{1}$Huazhong University of Science and Technology \qquad $^{2}$ARC Lab, Tencent IEG} \\[3pt]
{\normalsize \url{https://jarrentwu1031.github.io/WorldBind}}
}

\begin{document}
\twocolumn[{
\renewcommand\twocolumn[1][]{#1}%
\vspace{-2.0em}
\maketitle
\begin{center}
  \centering
  \captionsetup{type=figure}
  \vspace{-2.2em}
  \includegraphics[width=0.95\textwidth]{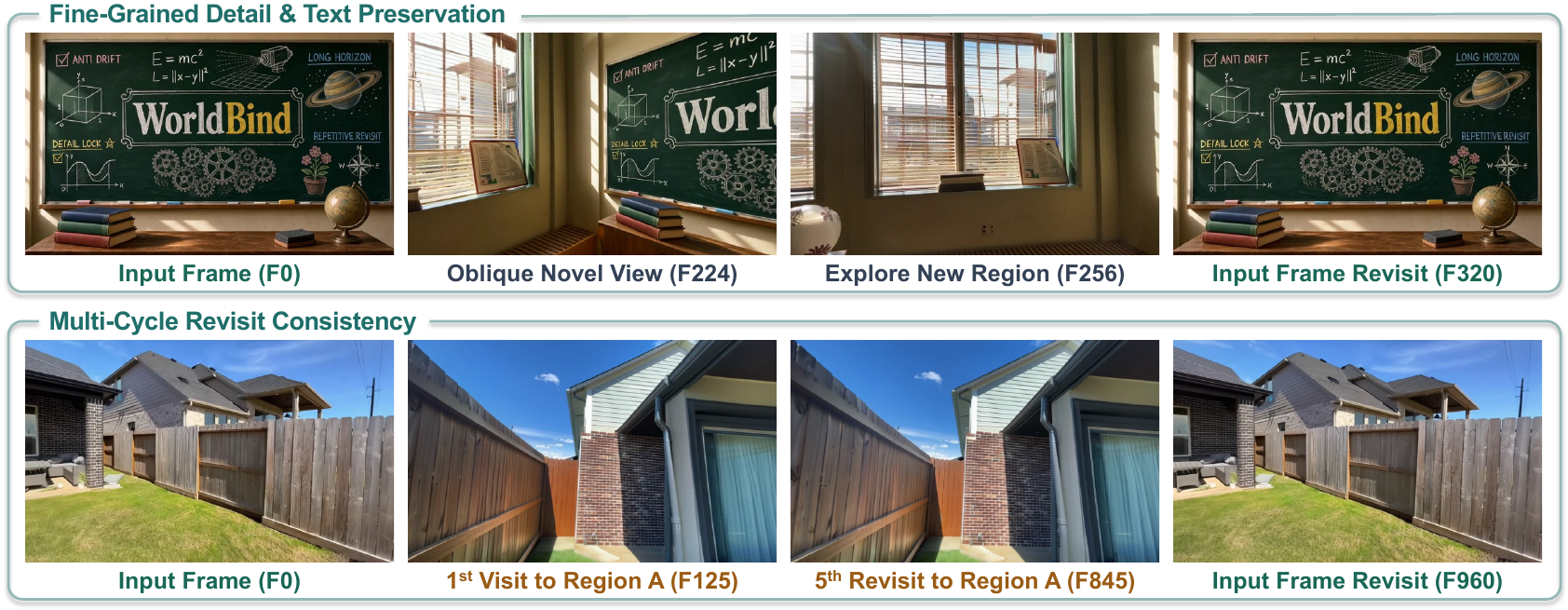}
  \caption{\textbf{WorldBind} maintains a surfel-anchored 3D memory via 2D association and historical keyframe anchoring for persistent world generation. It preserves fine-grained details and legible text across oblique novel views and revisits after out-of-view excursions, while suppressing closed-loop drift across multi-cycle revisits to both the initial view and explored regions.}
  \label{fig:teaser}
\end{center}
}]

\begingroup
\renewcommand\thefootnote{}%
\renewcommand\theHfootnote{corresponding}%
\footnotetext{$^{\dagger}$Project lead.\qquad $^{*}$Corresponding author.}%
\endgroup

\begin{abstract}
Generating persistent scenes across viewpoint changes in
video world models requires memory that can reliably consolidate generated
observations. Existing explicit 3D memories associate surfaces by noisy 3D
proximity and suffer from false splits/merges and in-place overwriting, whereas
retrieval-based memories lack consistent 3D surface alignment across novel views
and accumulate drifted revisit observations that contaminate future rollouts. We
present WorldBind, a video world model equipped with a hybrid surfel-anchored
memory that couples explicit 3D surfel geometry with historical keyframe
textures. Rather than relying on metric 3D alignment, our approach tracks
surface correspondences in 2D space, updates 3D surfel geometry only when
multi-view rays are consistent, and anchors appearance to trusted earlier
keyframes, which are backward-warped through surfel depth to synthesize
geometrically aligned conditioning views. Across controlled memory corruptions,
multi-cycle revisits, and long-horizon roaming benchmarks, WorldBind suppresses
closed-loop drift, maintains a compact memory footprint, and outperforms existing explicit 
3D and retrieval-based systems.
\end{abstract}
    
\section{Introduction}
\label{sec:intro}

Long-horizon world models must maintain a persistent scene across viewpoint
changes beyond short temporal context. Existing
memory system designs pursue this goal along two primary paradigms, explicit 3D
memory and retrieval-based memory, yet both progressively degrade
over long rollouts, albeit for complementary reasons.

In explicit 3D memory~\cite{gen3c,voyager,spmem,spatia,octworld}, observations
are lifted into 3D to maintain a spatial cache or fused global map for
spatially aligned conditioning. However, because generated frames inevitably suffer from
pose--content mismatch, monocular depth errors, and photometric drift,
determining whether a newly generated region depicts an already stored surface
by proximity in predicted 3D space is inherently fragile: tight geometric
supports miss prior surfaces and spawn duplicate layers (false splits),
whereas relaxed supports collapse distinct structures (false merges).
Furthermore, unconditionally updating fused 3D state with drifted observations
overwrites clean geometry and appearance. Conversely, retrieval-based
memory~\cite{cam,worldcrafter,vmem,lyra2,matrixgame35} avoids fragile global 3D
fusion by storing generated views or features in a history pool and retrieving
relevant context for the target camera. Yet without global surface
consolidation, retrieved context lacks consistent 3D alignment across novel
viewpoints, while unmerged history accumulates redundant and drifted
observations over long rollouts that contaminate subsequent generation.

We argue that overcoming both failure modes requires a hybrid design that
couples explicit 3D surface geometry with historical keyframe appearance via
two complementary mechanisms:
(1)~2D surface association to resolve the surface
matching problem of explicit 3D fusion, and
(2)~historical keyframe anchoring to prevent the in-place overwriting and
revisit contamination that plague explicit and retrieval-based memories alike.
First, rather than requiring two observations to align in noisy predicted 3D
space, 2D association can reliably determine whether a generated region
observes an existing physical surface despite pose, depth, and moderate
photometric drift. Second,
because each closed-loop regeneration pass compounds drift, earlier observations
of a surface remain free of accumulated multi-cycle drift compared with later revisits. Once a revisited
surface is matched, anchoring its appearance to trusted earlier keyframes
(without overwriting prior textures or admitting drifted revisit frames into
the pool) and updating 3D rays only when multi-view constraints agree
suppresses generation drift across multi-cycle revisits while keeping memory
compact (Fig.~\ref{fig:teaser}).

We realize these principles in \textbf{WorldBind}, a video world model built on
a surfel-anchored 3D memory.
Surfels act as persistent surface anchors whose 3D positions are triangulated
from accumulated viewing rays, while keyframes preserve intact, high-resolution
historical textures. During memory writing, predicted geometry retrieves visible
candidate surfels, and two-stage 2D association (short-range
tracking and keyframe fallback matching) binds current regions to
existing surfels. A geometric ray-consistency gate then decides whether an
accepted match updates the surfel's 3D ray system or binds the 2D observation without
perturbing geometry, while only unexplained regions spawn new surfels and
trigger selective keyframe promotion. During memory reading,
visible surfels rasterize query-view depth and vote for their anchored
keyframes, whose textures are occlusion-tested and backward-warped into the
query camera to condition world generation.

Our experiments validate this design across both controlled memory evaluations
and end-to-end closed-loop world generation, demonstrating that our approach
consistently suppresses drift accumulation, maintains compact memory across
repeated revisits, and outperforms existing explicit 3D and
retrieval-based memory systems. Our contributions are threefold:
\begin{itemize}
  \item We diagnose why existing world memories amplify closed-loop drift:
  explicit 3D memory suffers from fragile 3D-proximity surface association
  and in-place overwriting, whereas retrieval-based memory accumulates and
  retrieves drifted revisit frames without surface consolidation.
  \item We introduce WorldBind and its surfel-anchored memory
  that resolves surface association via split-gated 2D matching and
  prevents drift contamination by anchoring surfaces to trusted
  earlier keyframes.
  \item Across controlled backend corruptions and 961-frame closed-loop
  world generation, our method achieves sub-pixel revisit stability, compact
  memory footprint, and state-of-the-art long-horizon roaming performance
  (full benchmark results in the Suppl.).
\end{itemize}

\section{Related Work}
\label{sec:related}

\paragraph{Interactive World Models and Explicit 3D Memory}
Recent video world models turn video diffusion~\cite{wan} into interactive simulation~\cite{genie,genie2,genie3,oasis,diamond,gamengen} by combining streaming autoregressive generation and rollout distillation~\cite{diffusionforcing,fifodiffusion,rollingdiffusion,streamingt2v,magi1,historyguided,framepack,selfforcing,rollingforcing,causalforcing,causalforcingpp,longlive,helios} with action or camera control~\cite{motionctrl,cameractrl,cameractrl2,camco,vd3d,ac3d,recammaster,prope,ucpe,viewcrafter,trajectorycrafter} for long-horizon exploration~\cite{alayaworld,dreamxworld,lingbotworld2,matrixgame30,hyworld15,worldplay,worldplay2,hyworld20,hynomas,echowm,sanawm,cosmos3,yume,yume15,gamecraft,gamefactory,solarwm,abotworld}.
Because streaming context and camera conditioning alone cannot preserve scene content once regions leave the local window, explicit 3D memories lift observations into 3D or warp history views along target poses~\cite{gen3c,voyager,spmem,octworld,spatia,worldstereo,hyworld20,alayaevoke,anchorweave,i3dm,ucm,viewcrafter}, drawing on classical point, voxel, and surfel mapping~\cite{elasticfusion,surfelwarp,2dgs}:
GEN3C~\cite{gen3c}, Voyager~\cite{voyager}, and WorldStereo~\cite{worldstereo} maintain incrementally updated point clouds or geometric memories to guide target-view generation; SpMem~\cite{spmem} and OctWorld~\cite{octworld} fuse observations into TSDF volumes or octree maps; and Spatia~\cite{spatia} updates a persistent point-cloud memory across generation rounds.
However, these methods rely on predicted 3D proximity or append-only caching during write-back: under coupled pose and depth errors in generated frames, geometry-based association produces false splits and false merges, while unconstrained in-place updates feed drift back into future rollouts.

\begin{figure*}[t]
  \centering
  \includegraphics[width=0.99\textwidth]{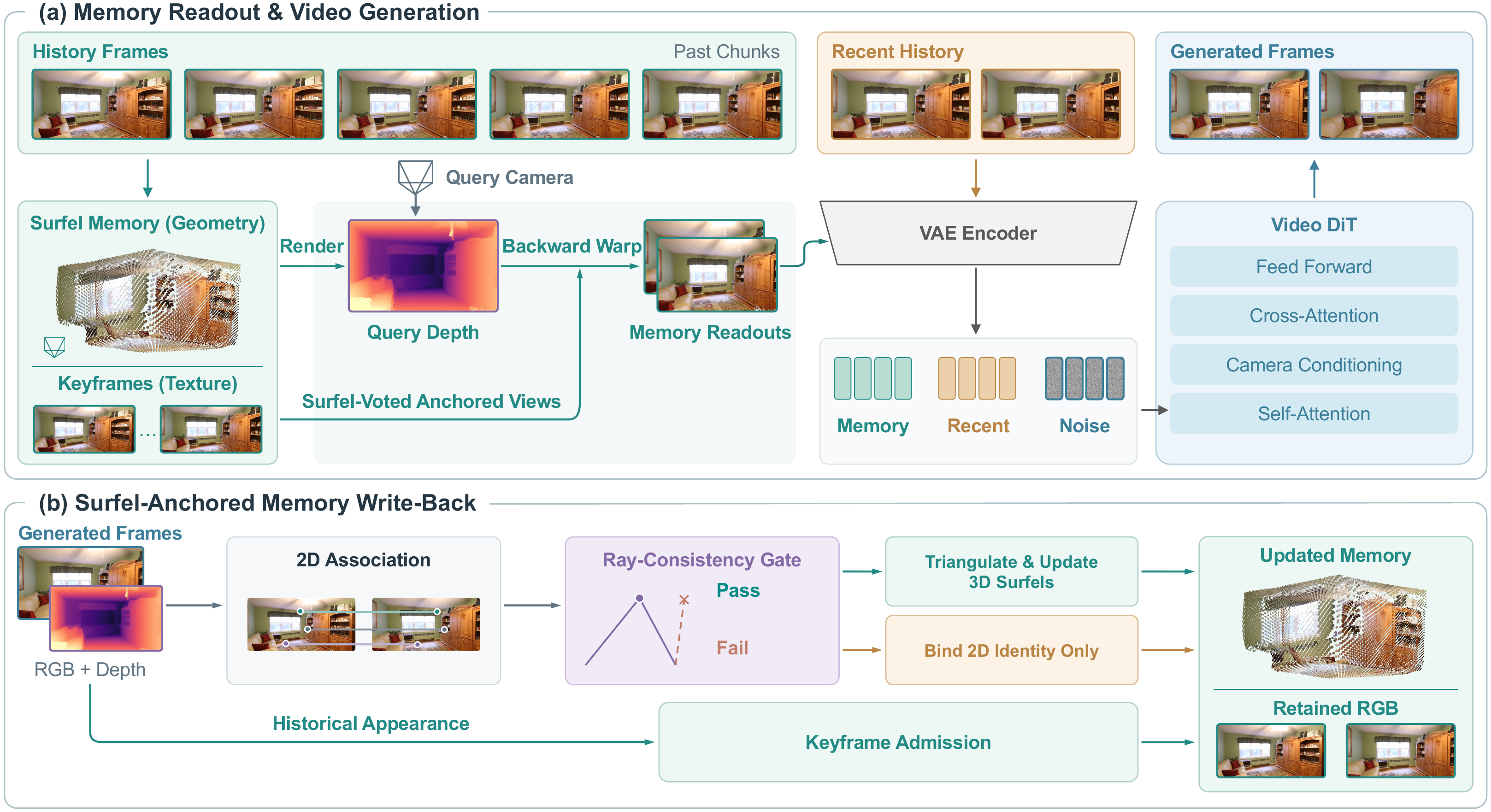}
  \caption{\textbf{Overview of WorldBind.}
  (a)~During readout and generation, our surfel memory renders query-view depth
  and votes for anchored historical keyframes, which are backward-warped,
  encoded, and concatenated with recent history and noise tokens to condition
  the Video DiT.
  (b)~During write-back, generated frames are associated with existing surfels
  via 2D association, filtered by a ray-consistency gate before updating 3D
  surfel geometry, and selectively admitted into the historical keyframe pool.}
  \label{fig:method}
\end{figure*}

\paragraph{Retrieval-Based World Memory}
A second line of work stores past frames, patches, or tokens in a history pool and selects relevant context via frustum overlap, surface indexing, correspondence routing, or patch reprojection~\cite{cam,vmem,lyra2,mosaicmem,matrixgame35,worldmem,relic,reworld,worldplay,hynomas,worldkv,worldpack,memoryforcing,addressablemem,memlearner,car,moc,smi}, or aggregates retrieved views through multi-view 3D encoders~\cite{lagernvs,lvsm,rayzer,vggt,worldcrafter,cinescene,gimworld}.
Other implicit approaches compress history into recurrent, state-space, or distilled memory tokens~\cite{statespacediffuser,lcssm,videossm,packandforce,worldplay2,infiniteworld,walkingimplicit,outofsight,lsm-world}.
Although VMem~\cite{vmem} also maintains surfels alongside stored views, it uses
predicted 3D surfels merely as a view-retrieval index and feeds whole retrieved
frames into attention, while unmerged history
pools~\cite{vmem,lyra2,worldcrafter} accumulate drifted revisit frames over long
rollouts.
In contrast, our method associates surfaces in 2D space, refines surfel geometry
via ray-gated triangulation, and uses the resulting 3D surfels to occlusion-test
and backward-warp trusted earlier keyframes into geometrically aligned target
views.

\paragraph{2D Correspondence and Multi-View Geometry}
Dense optical flow, feature matching, and point tracking~\cite{raft,roma,ufm,cotracker3} establish pixel-level 2D correspondence across views and time, while feed-forward geometry estimators~\cite{dust3r,mast3r,vggt,vggtomega,da3} predict dense depth, pointmaps, and camera poses directly from image streams.
Building on these advances, we integrate 2D correspondence with multi-view ray constraints to associate revisited surfaces and gate 3D surfel updates during closed-loop world generation.

\section{Surfel-Anchored 3D Memory}
\label{sec:method}

\subsection{Drift-Amplifying 3D Write-Back}
\label{sec:failure-analysis}

\paragraph{Generated Observations Are Not Metric Measurements}
At step $t$, the world model generates an image $I_t$ for camera $P_t$ with
predicted depth $D_t$, lifting a pixel $p$ to 3D via
$\mathbf{x}_t(p)=\pi^{-1}(p,D_t(p);P_t)$.  Unlike metric sensors where
repeated views of a static surface $i$ agree at its true location
$\mathbf{x}^*_i$, generated frames exhibit pose--content mismatch, depth errors,
and photometric drift, yielding displaced 3D estimates
$\mathbf{x}_t(p)=\mathbf{x}^*_i+\Delta\mathbf{x}_t(p)$ and drifted appearance
$I_t(p)$.

\paragraph{3D Proximity Does Not Reliably Associate Surfaces}
Append-only caches~\cite{gen3c,lsm-world} store every observation as new state,
accumulating duplicate layers whenever $\Delta\mathbf{x}_t(p)\neq\mathbf{0}$.
Fusion-based memories~\cite{spatia,octworld,spmem} instead merge an observation
into state $i$ within a 3D radius $\|\mathbf{x}_t(p)-\mathbf{x}_i\|\le\tau$.
Under coupled pose and depth errors, $\|\Delta\mathbf{x}_t(p)\|>\tau$ misses
prior support and spawns duplicate surfaces (false split), whereas enlarging
$\tau$ collapses distinct nearby structures (false merge); moreover,
unconditional updates overwrite clean history with drifted $I_t(p)$.

\paragraph{Write-Back Closes the Feedback Loop}
With $\mathcal{R}$, $\mathcal{G}$, and $\mathcal{U}$ denoting memory readout,
generation, and update on persistent memory $\mathcal{M}_t$, the closed loop
evolves as
\begin{equation}
  \begin{aligned}
    C_t&=\mathcal{R}(\mathcal{M}_{t-1},P_t),\\
    I_t&=\mathcal{G}(P_t,C_t),\\
    \mathcal{M}_t&=\mathcal{U}(\mathcal{M}_{t-1},I_t,D_t,P_t).
  \end{aligned}
  \label{eq:memory-feedback}
\end{equation}
Any false split, false merge, or appearance corruption written into
$\mathcal{M}_t$ degrades $C_{t+1}$ and compounds across rollout steps.
Breaking this feedback loop requires: (i)~associating surfaces in 2D space
rather than by predicted 3D proximity; (ii)~gating 3D geometric updates by
multi-view ray consistency while anchoring appearance to trusted earlier
keyframes (Sec.~\ref{sec:identity}); and (iii)~using 3D surfel geometry for
candidate retrieval and occlusion-aware readout
(Sec.~\ref{sec:readout}).

\subsection{Method Overview}
\label{sec:method-overview}

Our memory couples a global 3D surfel map with retained historical keyframes
(Fig.~\ref{fig:method}).  Each surfel stores 3D geometry (position, normal,
radius, and a multi-view ray accumulator) alongside 2D correspondence anchors,
while keyframes preserve intact historical RGB textures.  Write-back uses 2D
association and a ray-consistency gate to bind surfaces and update 3D
surfels (Sec.~\ref{sec:identity}), whereas readout rasterizes surfel depth and
backward-warps surfel-voted keyframes to condition the world model
(Sec.~\ref{sec:readout}).

\begin{figure}[t]
  \centering
  \includegraphics[width=0.99\columnwidth]{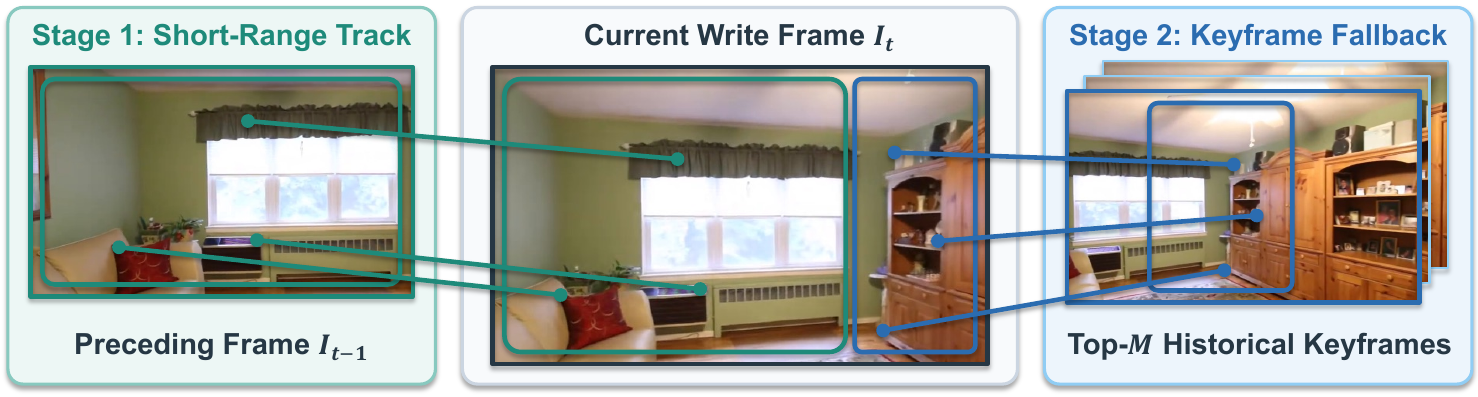}
  \caption{\textbf{Two-stage 2D association.}
  Stage~1 tracks overlapping regions from the preceding write frame $I_{t-1}$,
  while Stage~2 matches remaining visible surfels from the top-$M$ keyframes.}
  \label{fig:association}
\end{figure}

\subsection{Surfel-Anchored Memory Write-Back}
\label{sec:identity}
\label{sec:anchoring}

\paragraph{Two-Stage 2D Association}
Given a generated frame $I_t$ at camera $P_t$, we estimate its depth $D_t$ via
streaming DA3~\cite{da3}, align its global scale to the rendered surfel depth
$\hat D_t$, and extract the visible surfel set $\mathcal{V}_t$ from the
rasterized index map $J_t$.  To determine whether regions in $I_t$ re-observe
existing surfaces or expose new ones without relying on noisy 3D proximity, we
match in 2D image space using UFM-G~\cite{ufm}.  Each surfel $i$ tracks two 2D
anchors: a short-range anchor $(t_i^{\text{last}}, p_i^{\text{last}})$ at its
most recent matched frame, and a long-range anchor $(k_i, p_i^{\text{kf}})$ on
an associated keyframe (surfels spawned on a non-keyframe are bound at birth to
the latest keyframe via cycle-consistent 2D flow).

As shown in Fig.~\ref{fig:association}, association proceeds in two stages:
(1)~short-range tracking tracks surfels seen in the preceding write
($t_i^{\text{last}}=t-1$) from $I_{t-1}$ to $I_t$, where viewpoint change is
small;
(2)~long-range fallback matches remaining visible surfels in
$\mathcal{V}_t$ (including re-entering surfaces) from the top-$M$ keyframes
covering the most unmatched visible surfels.
For a source anchor $p_i^a$ in view $I_a$ ($a\in\{t-1, k_i\}$), the predicted
match $q_i=\Phi_{a\rightarrow t}(p_i^a)$ is accepted if it passes co-visibility
confidence, forward--backward consistency
$\|\Phi_{t\rightarrow a}(q_i)-p_i^a\|_2\le\epsilon_{\text{fb}}$, and a loose
projection window $\|\pi(\mathbf{x}_i;P_t)-q_i\|_2<\tau_{\text{proj}}$.
Unmatched visible surfels in textureless regions whose aligned depth $D_t$
agrees with $\hat D_t$ are also claimed to prevent duplicate spawning, while
leaving their 2D anchors unchanged so projection noise never seeds future
tracking.

\paragraph{Split-Gated Geometric State Update}
A valid 2D match confirms surface identity, yet pose--content mismatch or local
distortion in $I_t$ may still corrupt its 3D viewing ray.  Rather than
unconditionally fusing every matched ray, we decouple 2D association from 3D
geometry update via a ray-consistency gate (Fig.~\ref{fig:method}b).  For an
associated observation $j$ with camera center $\mathbf{o}_{ij}$, unit ray
$\mathbf{d}_{ij}$, and aligned depth $t_{ij}$, we check whether the ray is
geometrically consistent with both the surfel's birth ray and its current 3D
position $\mathbf{x}_i$, requiring bounded angular skew distance
to the birth ray and a bounded depth-normalized point-to-ray residual
$\|\mathbf{P}_{\perp}(\mathbf{d}_{ij})(\mathbf{x}_i-\mathbf{o}_{ij})\|_2/t_{ij}\le\tau_{\text{ray}}$,
where $\mathbf{P}_{\perp}(\mathbf{d}_{ij})=\mathbf{I}-\mathbf{d}_{ij}\mathbf{d}_{ij}^\top$.
If the gate passes, the observation updates the surfel's 3D position by
accumulating normal-equation terms that combine multi-view ray triangulation
($w_{\perp}$) with a weak depth prior ($w_{\parallel}\ll w_{\perp}$):
\begin{equation}
  \begin{aligned}
    \mathbf{A}_{ij}&=w_{\perp}\mathbf{P}_{\perp}(\mathbf{d}_{ij})
    +w_{\parallel}\mathbf{d}_{ij}\mathbf{d}_{ij}^\top,\\
    \mathbf{b}_{ij}&=\mathbf{A}_{ij}\mathbf{o}_{ij}
    +w_{\parallel}t_{ij}\mathbf{d}_{ij},
  \end{aligned}
  \label{eq:ray-terms}
\end{equation}
yielding $\mathbf{A}_i\leftarrow\mathbf{A}_i+\mathbf{A}_{ij}$,
$\mathbf{b}_i\leftarrow\mathbf{b}_i+\mathbf{b}_{ij}$, and
$\mathbf{x}_i=\mathbf{A}_i^{-1}\mathbf{b}_i$.
If the gate fails, we bind the 2D identity only (updating
$p_i^{\text{last}}=q_i$ and marking the surface as explained) while freezing
$(\mathbf{A}_i,\mathbf{b}_i)$ so transient geometric drift never corrupts the
3D map.  Accepted matches from different host views that land within a tight
pixel neighborhood and agree in depth and birth-ray geometry are merged into
the older surfel.

\paragraph{Historical Appearance Anchoring and Map Growth}
To prevent photometric drift from overwriting clean history, we anchor
appearance to immutable historical observations rather than blending colors
into a mutable texture.  A write frame becomes a keyframe if it is the first
write, if its pose exceeds $(\tau_{\text{trans}},\tau_{\text{rot}})$ from all
existing keyframes, or if newly uncovered regions exceed a fraction
$\tau_{\text{new}}$ of an $8\times8$ image grid.  Keyframes retain their full
RGB images intact and update $k_i$ for correspondence-confirmed surfels (while
preserving their birth keyframe),
whereas non-keyframes are released after short-range tracking so persistent
texture memory scales only with promoted keyframes.  Grid cells spawn new
surfels only when they have valid depth and are explained by neither an
accepted association footprint nor $\hat D_t$, while multi-scale surfel
refinement and free-space visibility carving maintain surface resolution and
prune spurious geometry over time (see the Suppl.\ for map maintenance details
and fixed hyperparameter settings).

\subsection{Memory Readout and World Generation}
\label{sec:readout}

\paragraph{Query-View Geometry}
For a query camera $P_q$, a spatial voxel index retrieves surfels intersecting
the viewing frustum.  We rasterize their oriented tangent disks with a
resolution-aware z-buffer to obtain query depth $\hat D_q$ and surfel-index
map $J_q$.  Edge-aware depth filtering then closes small inter-disk gaps on
continuous surfaces while preserving occlusion boundaries, before
back-projecting each valid pixel $p$ to a 3D query point
$\mathbf{X}_q(p)=\pi^{-1}(p,\hat D_q(p);P_q)$.

\begin{figure*}[t]
  \centering
  \includegraphics[width=0.96\textwidth]{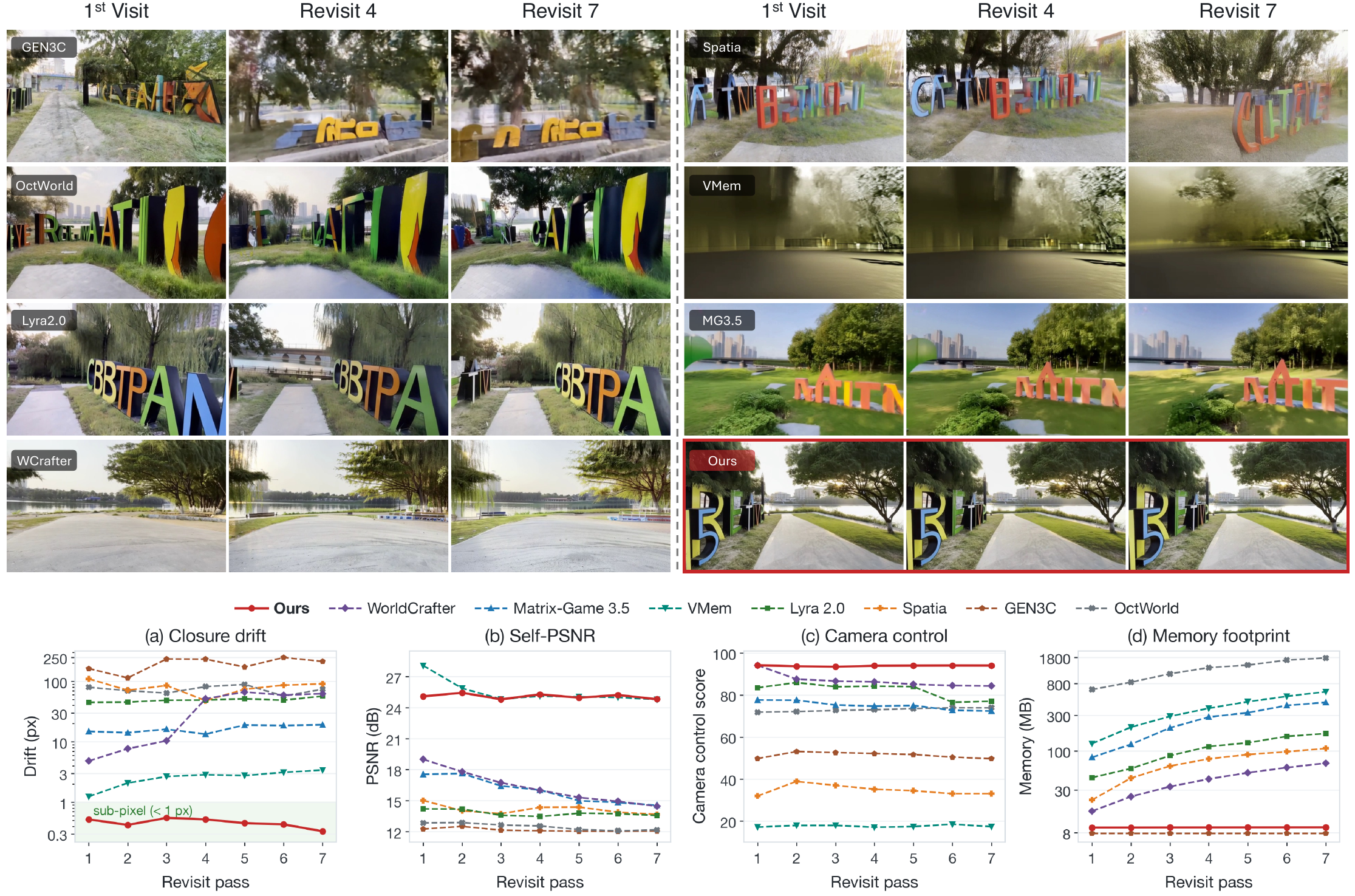}
  \caption{\textbf{Repetitive revisit and memory dynamics.}
  \textbf{Top:} Qualitative progression across 7 revisits ($961$ frames).
  \textbf{Bottom:} Quantitative evolution across revisit passes:
  (a)~closure drift, (b)~revisit self-PSNR, (c)~global camera control
  (single Pass-1 alignment, no per-cycle refitting), and
  (d)~persistent memory.
  Spatia uses last-valid carry-forward after early OOM/timeout truncation;
  VMem's high self-PSNR reflects blur collapse under stalled
  camera motion (Sec.~\ref{sec:revisit-dynamics}).}
  \label{fig:track-a-closedloop}
\end{figure*}

\paragraph{Surfel-Anchored Historical View Selection}
To color $\mathbf{X}_q(p)$, we form a candidate keyframe pool from the closest
keyframes in camera pose, augmented by the top keyframes receiving the most
votes from visible surfels in $J_q$ (each voting for its birth keyframe and
latest correspondence-confirmed keyframe $k_i$, with ties broken in favor of
earlier keyframes).  For each candidate keyframe $k$, we project
$\mathbf{X}_q(p)$ into $P_k$ and compare its depth against keyframe $k$'s
map-aligned depth to reject occluded samples.  We then greedily select up to
$K_{\text{max}}$ keyframes that maximize newly covered query pixels weighted by
pose proximity, and backward-warp their RGB observations in selection order:
\begin{equation}
  \hat I_q(p)=I_k\!\left(\pi(\mathbf{X}_q(p);P_k)\right).
  \label{eq:keyframe-warp}
\end{equation}
Beyond primary visible regions, pixels whose visible surfel is explicitly
anchored to keyframe $k$ admit a widened occlusion tolerance during warping so
confirmed 2D associations tolerate modest 3D geometric drift, while remaining
unobserved regions are filled via pull--push completion before VAE encoding
(see the Suppl.\ for readout details).

\paragraph{Causal World-Model Conditioning}
We integrate our memory with a chunked video world model~\cite{helios,worldcrafter} while strictly
preserving the causal loop in Eq.~\ref{eq:memory-feedback}.  Each 33-frame
generated chunk corresponds to nine latent-aligned frame slots
$s\in\{0,\dots,8\}$ (strided every four video frames).  Before generating chunk
$c$, we query the memory at its target camera slots $(2,4,6,8)$, encode the
four rendered RGB conditions with the video VAE, and supply the resulting four
latent frames as long-term spatial memory tokens alongside the model's short-
and mid-range temporal context (the first chunk uses zero memory tokens).
Only after chunk $c$ is generated do we estimate streaming DA3 depths across
its nine slots (fixing the global depth-to-pose scale on the initial chunk) and
write slots $(0,4,8)$ into the surfel map.  

\section{Experiments}
\label{sec:experiments}

\subsection{Experimental Setup}
\label{sec:exp-setup}

\begin{figure*}[t]
  \centering
  \includegraphics[width=0.96\textwidth]{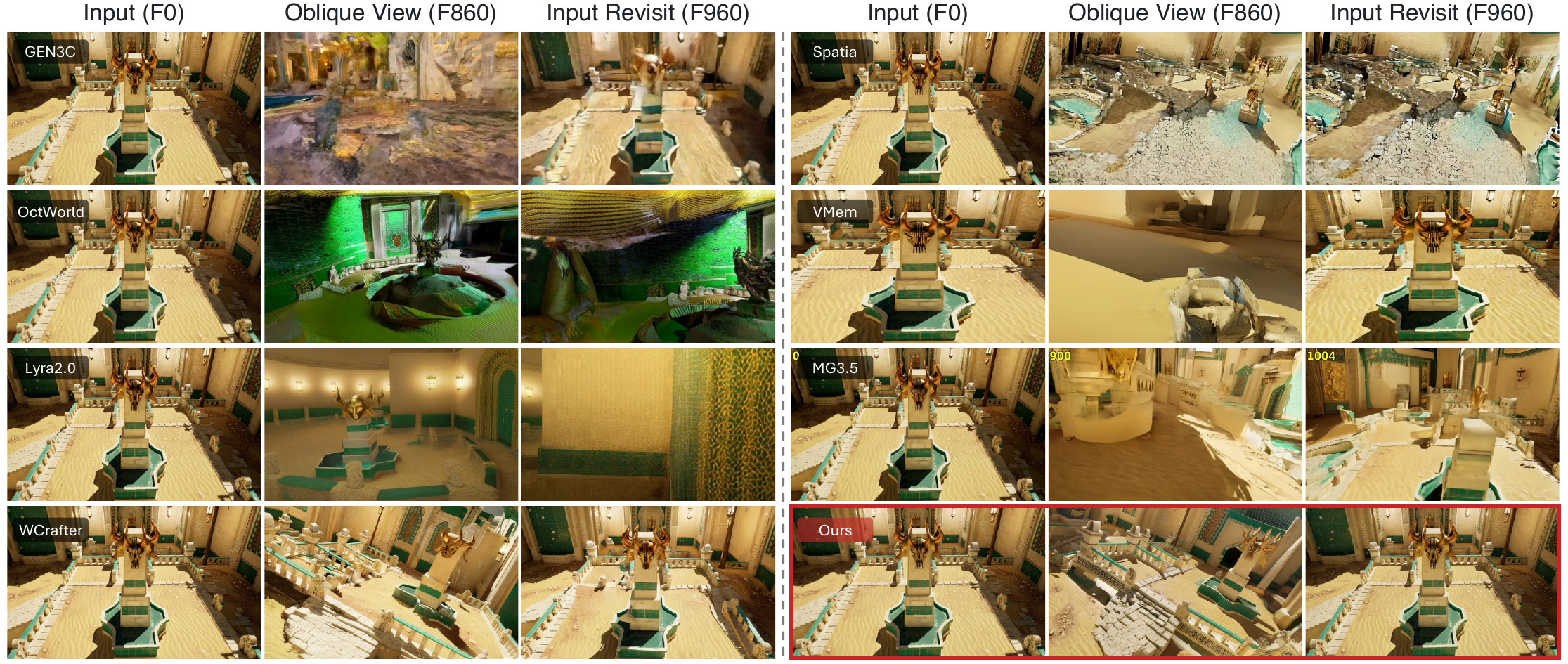}
  \caption{\textbf{Qualitative comparison on ORBIA long-horizon roaming} across
  input view (F0), oblique view (F860), and long-range revisit (F960).
  Panels are uniformly scaled for display (stretching VMem's native
  $576\times576$ intrinsics-adapted center crop; evaluation uses native
  resolutions).
  Matrix-Game~3.5's yellow indices ($0/900/1004$) reflect its 80+4 lookahead
  numbering ($j(0)=0$, and $j(t)=t+4\lfloor(t-1)/80\rfloor$ for $t\ge 1$);
  padding is stripped before evaluation to align with F0/F860/F960.}
  \label{fig:orbia-qualitative}
\end{figure*}

\begin{table*}[t]
  \centering
  \footnotesize
  \setlength{\tabcolsep}{3.1pt}
  \caption{\textbf{Closed-loop world generation comparison} on
  repeated revisits (left) and ORBIA~\cite{orbia} long-horizon roaming (right;
  full results in the Suppl.).
  $^*$2-frame buffer retaining initial seed and latest frame;
  $^\dagger$shares our base generator;
  $^\ddagger$inflated by low-frequency blur collapse and stalled camera
  (Cam.\ $17.30$);
  $^\S$OOM/timeout truncations use last-valid carry-forward.
  \textbf{Bold} / \underline{underline}: best / second-best.}
  \label{tab:system-comparison}
  \resizebox{\textwidth}{!}{%
  \begin{tabular}{l l cccccc ccccccc}
    \toprule
    & & \multicolumn{6}{c}{\textbf{Repeated Revisits (7 Cycles, 16 Trajectories)}}
    & \multicolumn{7}{c}{\textbf{Long-Horizon Roaming on ORBIA (32 Trajectories)}} \\
    \cmidrule(lr){3-8} \cmidrule(lr){9-15}
    \textbf{System} & \textbf{Memory Paradigm}
    & $\text{PSNR}_{r=7}\uparrow$ & $\text{PSNR}_{\text{mean}}\uparrow$
    & $\text{Drift}_{r=7}\downarrow$ & $\text{Drift}_{\text{mean}}\downarrow$
    & $\text{Cam.}_{r=7}\uparrow$ & \textbf{Mem.\ (MB)}$\downarrow$
    & \textbf{Cam.}$\uparrow$ & \textbf{Qual.}$\uparrow$
    & \textbf{Inp.}$\uparrow$ & \textbf{Rev.}$\uparrow$
    & \textbf{Geom.}$\uparrow$ & \textbf{Temp.}$\uparrow$
    & \textbf{Overall}$\uparrow$ \\
    \midrule
    GEN3C~\cite{gen3c} & RGB-D View Cache
    & 12.06 & 12.16 & 213.74\text{ px} & 197.13\text{ px} & 49.67 & \textbf{7.86}$^*$
    & 70.34 & 67.85 & 73.26 & 64.12 & 61.75 & 78.13 & 70.09 \\
    Spatia$^\S$~\cite{spatia} & Updatable Point Cloud
    & 13.67 & 14.15 & 91.05\text{ px} & 80.99\text{ px} & 33.00 & 107.85
    & 63.71 & 72.33 & 72.83 & 66.35 & 65.47 & 74.73 & 69.42 \\
    OctWorld~\cite{octworld} & Octree / OctMap 3D
    & 12.17 & 12.48 & 74.26\text{ px} & 73.80\text{ px} & 73.87 & 1767.81
    & 57.40 & 71.20 & 61.98 & 47.15 & 54.50 & 74.69 & 63.45 \\
    VMem~\cite{vmem} & Surfel-Indexed Views
    & \underline{24.81}$^\ddagger$ & \textbf{25.54}$^\ddagger$ & \underline{3.40\text{ px}} & \underline{2.59\text{ px}} & 17.30 & 622.33
    & 37.23 & 67.59 & 64.19 & 77.13 & 66.02 & 74.89 & 61.92 \\
    Lyra 2.0~\cite{lyra2} & Correspondence Routing
    & 13.57 & 13.79 & 56.97\text{ px} & 49.35\text{ px} & 76.97 & 170.99
    & 77.54 & 73.01 & 66.73 & 65.56 & 61.24 & 83.08 & 73.61 \\
    WorldCrafter$^\dagger$~\cite{worldcrafter} & Implicit RepEncoder
    & 14.45 & 16.32 & 62.53\text{ px} & 37.54\text{ px} & \underline{84.26} & 68.57
    & \underline{88.68} & \underline{75.64} & \underline{76.57} & \underline{81.49} & \underline{67.62} & \underline{88.21} & \underline{81.29} \\
    Matrix-Game 3.5~\cite{matrixgame35} & 3D Patch + Warped PRoPE
    & 14.55 & 16.00 & 19.18\text{ px} & 16.45\text{ px} & 72.38 & 447.44
    & 82.89 & 75.15 & 72.04 & 70.65 & 64.82 & 85.80 & 77.42 \\
    \midrule
    \textbf{Ours} & \textbf{Surfel-Anchored Memory}
    & \textbf{24.82} & \underline{25.09} & \textbf{0.33\text{ px}} & \textbf{0.46\text{ px}} & \textbf{93.99} & \underline{9.43}
    & \textbf{89.90} & \textbf{77.04} & \textbf{77.09} & \textbf{83.36} & \textbf{70.28} & \textbf{89.14} & \textbf{82.64} \\
    \bottomrule
  \end{tabular}%
  }
\end{table*}

\paragraph{Implementation Details}
We build our world model on Helios-base~\cite{helios} with UCPE~\cite{ucpe}
relative-camera attention, generating $33$-frame chunks at $640\times384$
resolution conditioned on $4$ prepended latent memory frames and short/mid-range
FramePack~\cite{framepack} history.  Initializing from the camera-conditioned
base checkpoint of WorldCrafter~\cite{worldcrafter} (without a memory module),
we curate paired memory-conditioning data from $6{,}011$ DL3DV~\cite{dl3dv}
videos (disjoint from evaluation scenes) annotated with DA3~\cite{da3} camera
poses/depths and Qwen2.5-VL~\cite{qwen25vl} captions, render causal memory views
from preceding chunks (Sec.~\ref{sec:readout}), and fine-tune a rank-128 DiT
LoRA and the UCPE branch for $10{,}000$ steps on 32 GPUs.  Our surfel-anchored
3D memory operates at $640\times384$ on an $8\times8$ spawn grid using
streaming DA3~\cite{da3} depth and UFM-G~\cite{ufm} matching without learned
memory parameters (see the Suppl.\ for full implementation details).

\paragraph{Benchmarks and Evaluation Tracks}

\noindent\textbf{Track A (Closed-loop world generation):}
We evaluate (1)~multi-cycle repeated revisits across 16 scene--trajectory cases
spanning Forward--Backward, Lateral+Yaw, and Yaw-$90^\circ$
motions over 7 full revisit cycles ($961$ frames per video); to prevent
first-frame attention-sink shortcuts, each trajectory begins with a $90^\circ$
in-place rotation so the initial frame leaves the field of view before
repeatedly revisiting newly generated regions.  We further evaluate
(2)~long-horizon roaming on 32 paired cases from the ORBIA benchmark~\cite{orbia} (16 short
$357$-frame and 16 linked long $961$-frame trajectories), deterministically
sampled with a fixed random seed via stratified balancing across all six
trajectory templates and scenes.

\noindent\textbf{Track B (Controlled memory-backend evaluation):}
To isolate memory backends from generator differences, all backends receive
the exact same observation stream, write schedule, and held-out read queries.
We evaluate (1)~causal readout quality (single forward pass without revisits)
and backend efficiency, and
(2)~multi-pass revisit robustness across three severity levels of camera-pose,
depth-scale, and photometric write drift when queried at clean held-out views.

\begin{figure*}[t]
  \centering
  \includegraphics[width=0.96\textwidth]{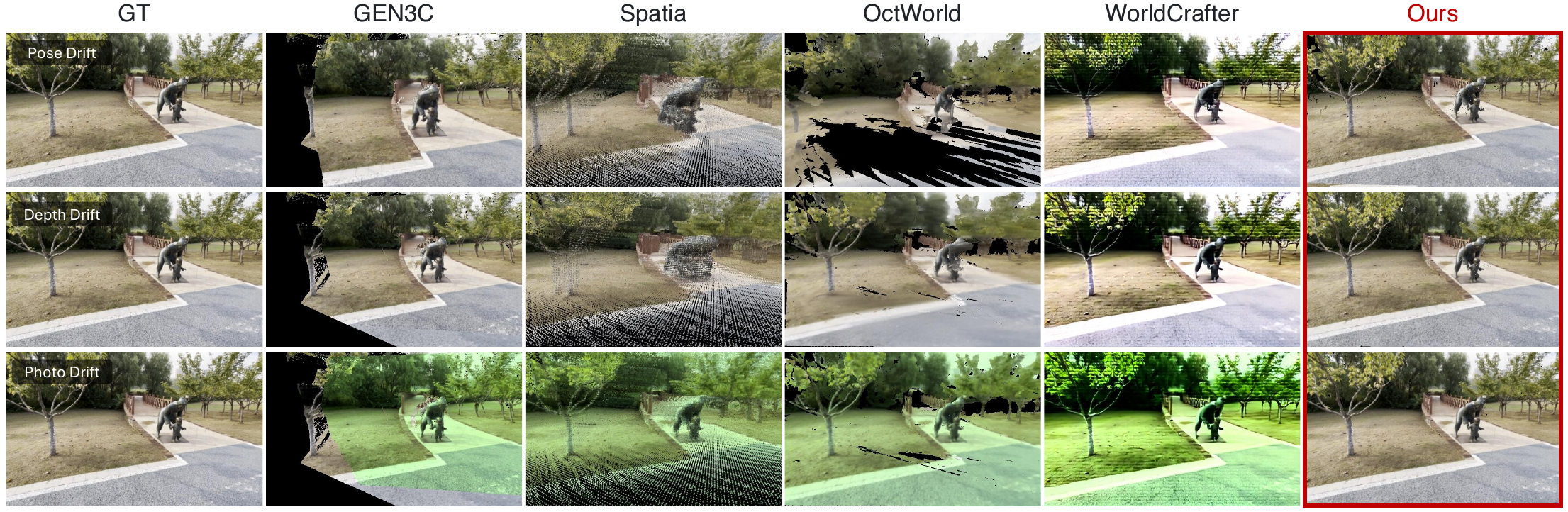}
  \caption{\textbf{Qualitative memory-backend readouts} at held-out
  query views under large pose, depth-scale, and photometric write drift.}
  \label{fig:track-b-backend}
\end{figure*}

\paragraph{Metrics}
In Track~A, we evaluate repeated-revisit consistency using revisit self-PSNR,
median correspondence drift (px) on forward--backward consistent pixels,
global ORBIA camera control (Cam., single Pass-1 alignment, no per-cycle
refitting), and resolution-normalized persistent memory (MB); for long-horizon roaming, we report the six
official ORBIA metrics covering camera control (Cam.), visual quality
(Qual.), input preservation (Inp.), revisit
consistency (Rev.), 3D geometric consistency (Geom.), and
long-horizon temporal stability (Temp.).  In Track~B and our ablation study
(Sec.~\ref{sec:ablation}), we report full-frame readout PSNR, LPIPS, valid read
coverage, amortized per-frame write/read latencies (ms/f), and persistent
surfel growth (see the Suppl.\ for metric definitions).

\subsection{End-to-End Closed-Loop World Generation}
\label{sec:main-comparison}

\noindent We compare against seven official world models across two memory
paradigms: explicit 3D memory (GEN3C~\cite{gen3c},
Spatia~\cite{spatia}, OctWorld~\cite{octworld}) and retrieval-based memory
(VMem~\cite{vmem}, Lyra~2.0~\cite{lyra2},
WorldCrafter~\cite{worldcrafter}, Matrix-Game~3.5~\cite{matrixgame35}).  All systems receive identical
source frames, prompts, and metric camera trajectories, adapted to each model's
native resolution via intrinsics-aware center cropping (e.g., $576\times576$ for
VMem).

\subsubsection{Repeated Revisit and Memory Dynamics}
\label{sec:revisit-dynamics}

World models require newly explored regions to remain persistently consistent
upon repeated revisits; unlike single-loop trajectories, multi-cycle revisits
strictly stress read--write stability and reveal how generation drift evolves
over time (Tab.~\ref{tab:system-comparison} left and
Fig.~\ref{fig:track-a-closedloop}).

Across all cases, our method maintains sub-pixel closed-loop drift
($0.33\text{ px}$ at $r=7$; $99.4\%$ valid pixels, identical $0.33\text{ px}$
unfiltered median),
high self-PSNR ($24.82\text{ dB}$), and stable camera control ($93.99$) from
$r=1$ to $r=7$, keeping revisited views geometrically aligned and visually
consistent after 7 cycles ($961$ frames).
In contrast, all baselines suffer visual degradation, structural distortion,
or trajectory drift; VMem's high self-PSNR ($24.81\text{ dB}$) reflects
low-frequency blur collapse under stalled camera motion (Cam.\ $17.30$),
and Spatia frequently terminates early before $961$ frames (OOM/timeout).

The persistent memory dynamics in Fig.~\ref{fig:track-a-closedloop}d further
reflect our surface consolidation.  From $r=1$ to $r=7$, our memory footprint grows by only
$1.01\times$, whereas baselines retaining long-term history expand
by $2.66\times\text{--}5.47\times$ (GEN3C keeps only two views).  Associating
revisited regions to existing surfels and anchors
suppresses redundant surface spawning and keyframe accumulation
over long rollouts (see the Suppl.\ for detailed memory breakdown).

\subsubsection{Long-Horizon Roaming on ORBIA}
\label{sec:official-comparison}

Tab.~\ref{tab:system-comparison} (right) and Fig.~\ref{fig:orbia-qualitative}
evaluate long-horizon roaming across the ORBIA benchmark~\cite{orbia}.  Our method achieves
the best performance across all six evaluation dimensions and the highest
overall score ($82.64$), with particularly clear gains on revisit consistency
(Rev., $83.36$) and 3D geometric consistency (Geom., $70.28$).
As shown in Fig.~\ref{fig:orbia-qualitative}, our method preserves coherent 3D
courtyard geometry and sharp architectural details from an oblique novel
viewpoint (F860) and faithfully recovers the initial scene appearance (F0)
upon long-range revisit (F960), showcasing both cross-view 3D consistency and
long-horizon revisit stability.
In contrast, baseline systems suffer from geometric collapse, blur, or
viewpoint drift across oblique views and long-range revisits.

\subsection{Controlled Memory-Backend Comparison}
\label{sec:backend-comparison}

\begin{table}[t]
  \centering
  \footnotesize
  \setlength{\tabcolsep}{3.0pt}
  \caption{\textbf{Controlled memory-backend comparison} across
  published official memory modules (\textbf{Causal Read}: single-pass forward
  readout; \textbf{Pose/Depth/Photo}: revisit readout under large write drift).}
  \label{tab:backend-comparison}
  \resizebox{\columnwidth}{!}{%
  \begin{tabular}{l cc c c c cc}
    \toprule
    & \multicolumn{2}{c}{\textbf{Causal Read}}
    & \textbf{Pose}
    & \textbf{Depth}
    & \textbf{Photo}
    & \multicolumn{2}{c}{\textbf{Cost (ms/f)}$\downarrow$} \\
    \cmidrule(lr){2-3} \cmidrule(lr){7-8}
    \textbf{Memory Backend}
    & PSNR$\uparrow$ & Cov.$\uparrow$
    & PSNR$\uparrow$
    & PSNR$\uparrow$
    & PSNR$\uparrow$
    & Write & Read \\
    \midrule
    GEN3C Cache~\cite{gen3c}
    & 15.05 & 91.2\%
    & 10.78
    & 11.30
    & 10.89
    & \textbf{45.8} & 9.8 \\
    Spatia~\cite{spatia}
    & 12.51 & 90.7\%
    & 13.83
    & 14.78
    & 13.86
    & 64.2 & 14.4 \\
    OctWorld~\cite{octworld}
    & 12.24 & 82.9\%
    & 12.61
    & 14.61
    & \underline{14.65}
    & 142.7 & \textbf{3.4} \\
    WorldCrafter RepEncoder~\cite{worldcrafter}
    & \underline{15.48} & \textbf{100.0\%}
    & \underline{14.28}
    & \underline{16.46}
    & 14.42
    & \underline{47.2} & 27.2 \\
    \midrule
    \textbf{Ours}
    & \textbf{15.88} & \underline{92.2\%}
    & \textbf{20.92}
    & \textbf{23.27}
    & \textbf{23.83}
    & 97.6 & \underline{6.8} \\
    \bottomrule
  \end{tabular}%
  }
\end{table}

\begin{figure}[t]
  \centering
  \includegraphics[width=0.92\columnwidth]{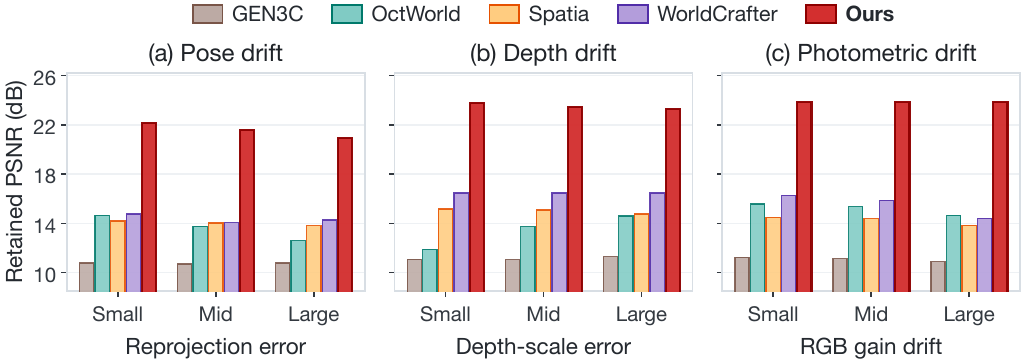}
  \caption{\textbf{Retained readout PSNR across drift levels} under
  increasing (a)~pose, (b)~depth-scale, and (c)~photometric write drift.}
  \label{fig:track-b-bars}
\end{figure}

\begin{figure*}[t]
  \centering
  \includegraphics[width=0.96\textwidth]{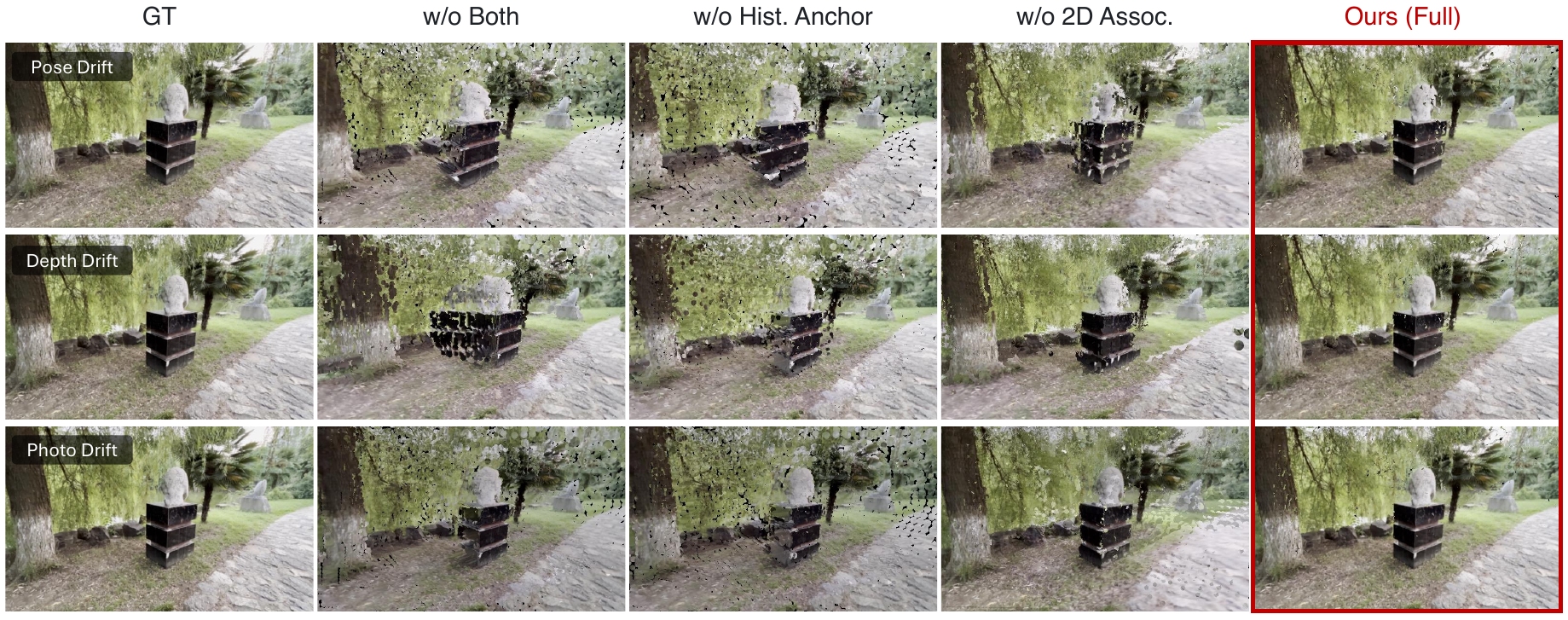}
  \caption{\textbf{Qualitative ablation of our core memory mechanisms} under
  large pose, depth-scale, and photometric write drift.}
  \label{fig:mechanism}
\end{figure*}

\noindent To isolate memory backends from video generators, we directly evaluate
official memory modules from published repositories (GEN3C Cache~\cite{gen3c},
Spatia~\cite{spatia}, OctWorld~\cite{octworld}, and
WorldCrafter RepEncoder~\cite{worldcrafter}) on real multi-pass
DL3DV~\cite{dl3dv} RGB-D streams under identical write schedules and held-out
query views (Tab.~\ref{tab:backend-comparison} and
Figs.~\ref{fig:track-b-backend}--\ref{fig:track-b-bars}; see the Suppl.\ for the
detailed Track~B write/read schedule and single-axis perturbation protocol).

\paragraph{Causal Readout Quality and Backend Efficiency}
Under single-pass causal exploration without revisits (\textbf{Causal Read}),
where held-out query views contain newly exposed regions not yet fully covered
by prior writes, our backend achieves the highest full-frame readout
PSNR ($15.88\text{ dB}$) with $92.2\%$ valid coverage and a low amortized
read/write overhead of $6.8\text{ ms}$/$97.6\text{ ms}$ per generated video
frame ($<\!2\%$ of 50-step Base sampling; see Suppl.\ for H20 timing).  Although
RepEncoder reports $100\%$ coverage by hallucinating unobserved
regions from dense latents, its implicit readout is over-smoothed and loses
fine textures that our keyframe-anchored readout preserves.

\paragraph{Retained Quality under Pose, Depth, and Photometric Drift}
During multi-pass revisit (after pass $0$ establishes scene coverage),
injecting increasing pose, depth-scale, and photometric drift on write passes
$\ge 1$ at clean held-out queries (Figs.~\ref{fig:track-b-backend} and
\ref{fig:track-b-bars}) highlights our backend's flat PSNR and sharp
readouts ($20.92\text{--}23.83\text{ dB}$ under large drift).  In
contrast, explicit 3D backends (GEN3C, Spatia, OctWorld) suffer
ghosting, structural fragmentation, and color overwriting as drifted
writes corrupt their 3D state, while RepEncoder
absorbs drifted writes into its retrieved latents, causing global
viewpoint shifts and severe color casts.

\subsection{Ablation Study}
\label{sec:ablation}

Finally, we ablate our two core mechanisms, 2D
surface association (vs.\ depth-consistency-only association) and historical anchoring (split-gated ray updates with immutable keyframe readout vs.\ latest-frame overwriting), within the
same surfel representation and write/read schedule (Fig.~\ref{fig:mechanism} and Tab.~\ref{tab:ablation}; see the Suppl.\ for sub-component and closed-loop generation ablations).

\paragraph{Role of 2D Surface Association}
Comparing w/o 2D Assoc.\ against Ours (Full) isolates the
effect of 2D association when historical anchoring is enabled.
Without 2D association, write-back relies on 3D depth-consistency checks alone
(without 2D matching); under pose or depth drift, revisited surfaces
fail to match existing surfels and repeatedly spawn redundant, misaligned
surfel layers ($2.15\times$ growth vs.\ $1.31\times$ for Ours).  At
readout, these competing surfel layers pull textures from inconsistent
keyframes, producing severe ghosting and structural fragmentation on the stone
pedestal and foliage (Fig.~\ref{fig:mechanism}, col.~4).  Enabling two-stage 2D
association accurately consolidates revisited surfaces into existing surfels
and eliminates ghosting, lifting readout PSNR by $+3.72\text{ to }+6.04\text{ dB}$
across all drift axes.

\paragraph{Role of Historical Anchoring}
Comparing w/o Hist.\ Anchor against Ours (Full) isolates the
state update policy when 2D association is active.  Although 2D
association correctly links revisited surfaces and keeps surfel growth
compact ($1.36\times$), allowing follow-current updates to overwrite canonical
state and promote drifted keyframes causes severe geometric tearing and
photometric darkening and color shift (Fig.~\ref{fig:mechanism}, col.~3).  Removing both
mechanisms (w/o Both) combines surface duplication ($2.28\times$ growth)
with appearance overwriting.  Together, Fig.~\ref{fig:mechanism} and
Tab.~\ref{tab:ablation} confirm that 2D association and historical anchoring
are strongly synergistic: 2D association prevents false surface splitting by
consolidating revisits onto persistent surfels, while historical anchoring
ensures those surfels preserve clean canonical geometry and appearance across
repeated writes. 

\begin{table}[t]
  \centering
  \footnotesize
  \setlength{\tabcolsep}{2.6pt}
  \caption{\textbf{Quantitative ablation} of 2D surface association
  (\textbf{2D Assoc.}) and historical geometry/appearance anchoring (\textbf{Anchor}).}
  \label{tab:ablation}
  \resizebox{\columnwidth}{!}{%
  \begin{tabular}{l cc cc cc cc c}
    \toprule
    & \multicolumn{2}{c}{\textbf{Mechanism}}
    & \multicolumn{2}{c}{\textbf{Pose Drift}}
    & \multicolumn{2}{c}{\textbf{Depth Drift}}
    & \multicolumn{2}{c}{\textbf{Photo Drift}}
    & \textbf{Surfel} \\
    \cmidrule(lr){2-3} \cmidrule(lr){4-5} \cmidrule(lr){6-7} \cmidrule(lr){8-9}
    \textbf{Ablation Variant}
    & \textbf{2D Assoc.} & \textbf{Anchor}
    & PSNR$\uparrow$ & LPIPS$\downarrow$
    & PSNR$\uparrow$ & LPIPS$\downarrow$
    & PSNR$\uparrow$ & LPIPS$\downarrow$
    & \textbf{Growth}$\downarrow$ \\
    \midrule
    w/o Both
    & $\times$ & $\times$
    & 13.74 & 0.514
    & 14.29 & 0.454
    & 15.53 & 0.444
    & $2.28\times$ \\
    w/o Hist.\ Anchor
    & $\checkmark$ & $\times$
    & 13.23 & 0.559
    & 16.18 & 0.448
    & 15.17 & 0.483
    & \underline{$1.36\times$} \\
    w/o 2D Assoc.
    & $\times$ & $\checkmark$
    & \underline{17.20} & \underline{0.389}
    & \underline{17.23} & \underline{0.383}
    & \underline{18.94} & \underline{0.335}
    & $2.15\times$ \\
    \midrule
    \textbf{Ours (Full)}
    & \checkmark & \checkmark
    & \textbf{20.92} & \textbf{0.224}
    & \textbf{23.27} & \textbf{0.167}
    & \textbf{23.83} & \textbf{0.144}
    & $\mathbf{1.31\times}$ \\
    \bottomrule
  \end{tabular}%
  }
\end{table}
\section{Discussion}
\label{sec:conclusion}

We presented \textbf{WorldBind}, a video world model with a surfel-anchored 3D
memory for persistent, long-horizon world generation.  By decoupling 2D surface association from
3D geometric state update and anchoring appearance to
trusted earlier keyframes, our memory remains resilient to closed-loop
generation drift while maintaining a compact memory footprint across long
rollouts.

Several limitations remain.  First, our framework currently targets static
scenes and does not explicitly model dynamic objects.  Second, write-back
relies on off-the-shelf depth estimation and 2D matching, which can degrade on
sub-grid thin structures, featureless/specular surfaces, and extreme viewpoint changes.  Jointly
learning correspondence and depth with the generator, or incorporating
semantic priors for object-aware consolidation, are promising future
directions.

{
    \small
    \bibliographystyle{ieeenat_fullname}
    \bibliography{main}
}

\end{document}